\documentclass{article}

\ifdefined\pdfcompresslevel\pdfcompresslevel=1\relax\fi
\usepackage{microtype}
\usepackage{graphicx}
\usepackage{subfigure}
\usepackage{xcolor}
\definecolor{acRetrieval}{HTML}{315B6C}
\definecolor{acCompetition}{HTML}{59377F}
\definecolor{acAdmission}{HTML}{9F3568}
\usepackage{booktabs} 

\usepackage{xurl}
\usepackage{hyperref}

\usepackage[accepted]{icml2025}
\hypersetup{pdfsubject={Semantic caching for language model inference}}
\usepackage{etoolbox}
\makeatletter
\ifdefined\isaccepted
  \renewcommand{\ICML@appearing}{}
  \patchcmd{\printAffiliationsAndNotice}{Correspondence to:}%
    {\par\noindent\textsuperscript{*}Corresponding authors\enspace}{}{}
  \patchcmd{\printAffiliationsAndNotice}{\ \\ \Notice@String}{}{}{}
\fi
\makeatother

\usepackage{amsmath}
\usepackage{amssymb}
\usepackage{mathtools}
\usepackage{amsthm}

\usepackage[capitalize,noabbrev]{cleveref}

\theoremstyle{plain}
\newtheorem{theorem}{Theorem}[section]
\newtheorem{proposition}[theorem]{Proposition}

\newtheorem{corollary}[theorem]{Corollary}
\theoremstyle{definition}
\newtheorem{definition}[theorem]{Definition}

\theoremstyle{remark}

\icmltitlerunning{AstralCache}
\begin{document}
\twocolumn[
\icmltitle{AstralCache: Semantic Caching via Answer Selection and Trusted Reuse with Adaptive Learning}
\icmlsetsymbol{corr}{*}
\begin{icmlauthorlist}
\icmlauthor{Hongyue Wang}{ruc}
\icmlauthor{Hanfang Yang}{ruc,corr}
\icmlauthor{Yuheng Ma}{ecnu,corr}
\end{icmlauthorlist}
\icmlaffiliation{ruc}{School of Statistics, Renmin University of China, Beijing, China}
\icmlaffiliation{ecnu}{School of Statistics, East China Normal University, Shanghai, China}
\icmlcorrespondingauthor{Hanfang Yang}{hyang@ruc.edu.cn}
\icmlcorrespondingauthor{Yuheng Ma}{yhma@sfs.ecnu.edu.cn}

\icmlkeywords{semantic caching, retrieval, online learning, error control}

\vskip 0.3in
]

\begingroup
\makeatletter\let\@footnotetext\H@@footnotetext\makeatother
\printAffiliationsAndNotice{}
\endgroup

\begin{abstract}
Semantic caching reduces inference costs by reusing previously generated responses for semantically similar requests. However, in existing approaches, \emph{myopic selection} overlooks agreement and conflict among closely matched candidates, while \emph{conservative admission} limits reuse by relying solely on the verification history of individual entries. In both cases, the evidence needed to make better decisions may already exist elsewhere in the cache. Motivated by this observation, we introduce AstralCache, a semantic caching framework that shares evidence across entries at both stages. For selection, AstralCache uses Shapley values to capture how candidates support or contradict one another, allowing collective evidence to overturn a narrow advantage in matching score. For admission, it learns from verification feedback across entries to recognize reliable reuse opportunities even for newly cached responses. We derive an exact linear-time algorithm for computing all Shapley values given the matching scores and establish asymptotic Bayes optimality under mild conditions. We further prove that AstralCache controls the error rate with high probability. Extensive experiments on seven text benchmarks show that AstralCache outperforms state-of-the-art semantic caches with both single- and multi-vector retrieval. Under matched error budgets, its correct reuse rate exceeds that of the strongest baseline by up to 24.47 percentage points.
\end{abstract}

\section{Introduction}

\begin{figure*}[!t]
  \centering
  \setlength{\abovecaptionskip}{4pt}
  \includegraphics[width=\textwidth]{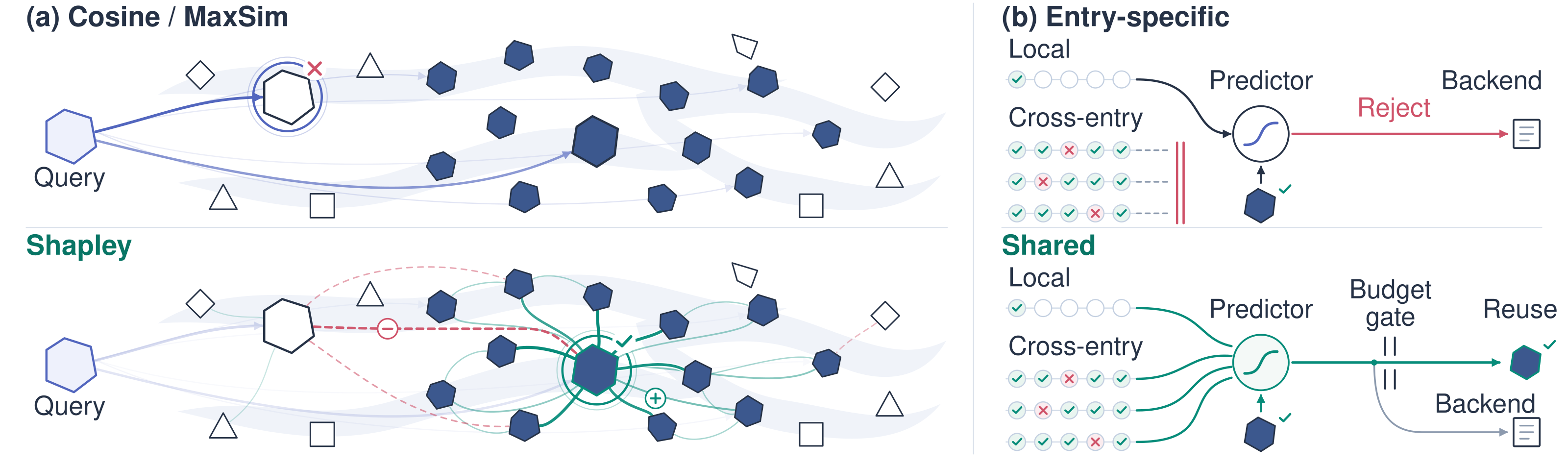}
  \caption{\textbf{How evidence from other entries changes two cache decisions.}
  (a) The highest-scoring match proposes the wrong answer. Support from candidates with the same label (solid green) and conflict with other labels (dashed red) change which response has the highest Shapley value.
  (b) With few checks of the selected entry, a local predictor rejects a correct answer. A shared predictor can draw on checks of other entries and admit the answer when the budget allows.}
  \label{fig:motivation}
  \vspace{-4pt}
\end{figure*}

Large language models (LLMs) support applications ranging from conversational assistance to tool use and software engineering~\citep{yao2023react,yang2024sweagent}.
Repeated inference incurs computational cost and latency, while remote model calls add API charges and network delays~\citep{bang2023gptcache}.
Semantic caching can avoid a model call when a stored answer also fits a new prompt, as when a user paraphrases an earlier question~\citep{bang2023gptcache,schroeder2026vcache}.

A semantic cache must decide \emph{which answer to select} and \emph{when to reuse it}. Early systems use a similarity threshold for reuse~\citep{bang2023gptcache,li2024scalm,gill2025meancache}. vCache selects the closest entry and uses its verification history to learn how reliable a match at a given score is~\citep{schroeder2026vcache}. MVR-cache refines retrieval by learning to segment prompts and matching their segments, while retaining vCache's admission policy~\citep{noshad2026mvrcache}. These approaches face two limitations.

\textbf{Myopic selection.} Both vCache and MVR-cache select the candidate with the highest matching score. When close matches disagree, even a narrow lead can determine the answer (Figure~\ref{fig:motivation}(a)). Consider a Classification request that asks whether a review is friendly. The top match among the 33 candidates retrieved by MVR-cache is a review that begins positively but ends in disappointment. Its cached answer is \texttt{NO}. The runner-up answers \texttt{YES} and trails by just $0.0066$ in rescaled matching score. Another close match also answers \texttt{YES}. The two entries agree with the backend, yet their agreement plays no role in the selection.

\textbf{Conservative admission.} Even when the cache finds the correct answer, it may still call the backend. Under the admission policy shared by vCache and MVR-cache, a newly stored entry must accumulate its own verification history. Checks of other entries under similar conditions do not count toward this decision (Figure~\ref{fig:motivation}(b)). In our vCache runs at a $4.5\%$ error budget, this lack of local history led to a missed opportunity for correct reuse on $20.18\%$ of all Arena requests and $21.37\%$ of all Search requests. In each case, the cached answer met the benchmark's matching criterion.

Although these limitations arise at different stages, both stem from treating cache entries in isolation. They suggest a common design principle for semantic caching---\emph{share evidence across cache entries at both stages}. For selection, that evidence comes from the answers competing for the current request. For admission, it comes from past checks of other entries under similar conditions.

We introduce \textsc{AstralCache} (\textbf{A}nswer \textbf{S}election and \textbf{T}rusted \textbf{R}euse with \textbf{A}daptive \textbf{L}earning) to put this principle into practice. Its two components operate on the cached answers and matching scores supplied by either a single-vector or a multi-vector retriever.

\textbf{Candidate competition.} Retrieval ranks individual cache entries, yet evidence for an answer often spans multiple entries. Drawing on cooperative game theory~\citep{shapley1953value,ghorbani2019data}, \textsc{AstralCache} uses Shapley values to capture how each candidate contributes to the choice in the presence of its peers. Candidates supporting the same answer reinforce one another, while those proposing conflicting answers compete according to their relevance to the incoming request.

This interaction preserves the retriever's ranking among candidates that agree on the answer. When answers differ, collective support from several close matches can outweigh the individual advantage of the highest-scoring candidate.

\textbf{Shared reuse admission.} The collective evidence that guides answer selection also helps the cache assess the reliability of its choice. At a given matching score, a candidate may enjoy broad support or face close competition from a conflicting answer. Although individual queries vary, these patterns of agreement and conflict recur across requests.

Each backend check records whether the proposal was correct, its matching score, and the degree of agreement among candidates. Within each task and output format, \textsc{AstralCache} pools these checks in a shared controller. Even on its first retrieval, an entry can benefit from checks of similar matches.

On Classification with a 70B model and a $4\%$ error budget, \emph{roughly two in five} correct reuses came from entries that had never been checked as candidates. We observed this pattern with both retrievers (Section~\ref{sec:live_serving}).

A wrong proposal becomes a reuse error only if the cache returns it. Yet each reuse saves the very backend call that would reveal the mistake. To observe errors among the answers it would reuse, \textsc{AstralCache} sends a random sample of approved requests to the backend. These checks tell the controller how much of its error budget it can spend on subsequent requests (Section~\ref{sec:theory}).

Our contributions are as follows.
\begin{itemize}
    \setlength{\itemsep}{5pt}
    \setlength{\parskip}{0pt}
    \setlength{\parsep}{0pt}
    \item \textbf{A unified caching framework.} \textsc{AstralCache} combines competition among retrieved answers with a shared reuse controller under either retrieval representation.
    \item \textbf{Efficient selection and Bayes optimality.} Given the matching scores, we compute all $K$ Shapley values in $O(K)$ time. We bound the selector's excess risk for a finite candidate pool and establish conditions under which it vanishes as the cache grows.
    \item \textbf{High-probability error control.} We prove that the fraction of all requests answered incorrectly from cache stays within the prescribed budget simultaneously at every prefix of the request stream.
    \item \textbf{Empirical evaluation.} Offline replay on seven text benchmarks and end-to-end serving with a 70B model demonstrate gains in correct reuse and reductions in backend calls across both retrieval settings.
\end{itemize}

\clearpage

\section{Preliminaries}
\label{sec:preliminaries}

\subsection{Semantic Caching}

A semantic cache reuses stored responses to reduce backend calls.
Following vCache and MVR-cache
\citep{schroeder2026vcache,noshad2026mvrcache},
let $x$ denote an incoming prompt, $E(x)$ its single-vector embedding, and $r(x)=\operatorname{LLM}(x)$ the backend response.
For cached prompts $C=\{x_1,\ldots,x_n\}$, a single-vector
cache stores
\begin{equation}
    D=\big\{
    \big(E(x_i),r(x_i),O(x_i)\big)
    \big\}_{i=1}^{n},
    \label{eq:cache_contents}
\end{equation}
where $O(x_i)$ records past checks of entry $i$.
Using cosine similarity, let
$s_i(x)=\operatorname{sim}(E(x),E(x_i))$.
For a nonempty cache, nearest-neighbor retrieval proposes
\begin{equation}
    \operatorname{nn}(x)
    \in\arg\max_{x_i\in C}s_i(x).
    \label{eq:matching_selection}
\end{equation}
Write $s(x)$ for the selected entry's score.
The reuse policy $P$ either returns its stored response
(\emph{exploitation}) or calls the backend for $r(x)$
(\emph{exploration}).
When no candidate is available, the cache calls the backend. When a candidate exists, a backend call also reveals whether its response matched and supplies a new observation for the cache.

\subsection{Caching Policy in vCache}

For a selected entry $y=\operatorname{nn}(x)$, let $c(x)=1$
if $r(y)$ matches $r(x)$ under the task's response-matching rule, and $c(x)=0$ otherwise.
The history $O(y)$ records pairs $(s(x),c(x))$ from past
requests that selected $y$ and invoked the backend.
vCache fits an entry-specific sigmoid to these observations
by maximum likelihood \citep{schroeder2026vcache}:
\begin{equation}
    L(s;t_y,\gamma_y)
    =\frac{1}{1+\exp[-\gamma_y(s-t_y)]},
    \qquad \gamma_y>0.
    \label{eq:vcache_correctness}
\end{equation}
The fitted threshold $t_y$ and slope $\gamma_y$, together
with confidence bounds and the error tolerance $\delta$,
determine an exploration probability $\tau(x)$.
The policy calls the backend with probability $\tau(x)$ and reuses $r(y)$ otherwise. An entry selected for the first time has no checks of its own, even if similar entries have been checked many times.

\subsection{Multi-Vector Retrieval}

MVR-cache retains the vCache reuse policy and changes how
it retrieves the proposed entry \citep{noshad2026mvrcache}.
ColBERT introduced token-level late interaction for retrieval~\citep{khattab2020colbert}. MVR-cache uses prompt segments as the units of comparison. A learned model with parameters $\Theta$ segments each prompt, and a shared encoder embeds the resulting segments.
Write $V_\Theta(x)=(e_a)_{a=1}^{m}$ and
$V_\Theta(x_i)=(e_{i,b})_{b=1}^{n_i}$
for the query and cached-prompt representations.
Let \(M_{ab}=\cos(e_a,e_{i,b})\). Each query segment finds its best match in the cached prompt, and each cached segment does the same in reverse. The segmentation-aware MaxSim score averages the two directions:
\begin{equation}
 s_\Theta(x,x_i)=\frac{\sum_a\max_b M_{ab}}{2m}
                 +\frac{\sum_b\max_a M_{ab}}{2n_i}.
 \label{eq:mvr_score}
\end{equation}
MVR-cache proposes the entry with the highest score. We write
\(\mathcal N(x)\subseteq\{1,\ldots,n\}\) for the indices of the candidates retrieved for \(x\). Either representation can supply this pool. When its closest entries disagree, the scores alone say how well each prompt matches but do not tell us how much support each answer has.

\subsection{Shapley Value}

Fix a query $x$ and its $K=|\mathcal N(x)|>0$ retrieved candidates. A \emph{coalition} is any subset $S$ of these candidates. Its utility $U(S)$ is a score for the group as a whole, with $U(\varnothing)=0$. To assign credit to one candidate $i$, imagine revealing the candidates in random order. If $S$ has already appeared, adding $i$ changes the score by $U(S\cup\{i\})-U(S)$. Averaging this change over all orders gives its Shapley value~\citep{shapley1953value},
\begin{equation}
    \phi_i(U)
    =
    \frac{1}{K}
    \sum_{S\subseteq\mathcal N(x)\setminus\{i\}}
    \frac{
        U(S\cup\{i\})-U(S)
    }{
        \binom{K-1}{|S|}
    }.
    \label{eq:shapley_definition}
\end{equation}

\subsection{Problem Formulation}

Given an error budget \(\delta\), the text cache seeks to maximize reuse while keeping erroneous reuses within a \(\delta\) fraction of all requests at every prefix, with probability at least \(1-\alpha_{\rm ctl}\). A reuse is erroneous when the cached answer fails the task's response-matching rule against the backend response \(r(x)\).

Before seeing \(r(x)\), the cache must choose a candidate from \(\mathcal N(x)\) and decide whether to return its response. It has the prompt, matching scores, stored responses and prior verification outcomes. For text, the label \(Y_i\) groups responses with identical normalized text within the same task and output format. The cache assigns this label when it stores a backend response.

\section{\textsc{AstralCache}}
\label{sec:astralcache}

\begin{figure*}[t]
\centering
\includegraphics[width=\textwidth]{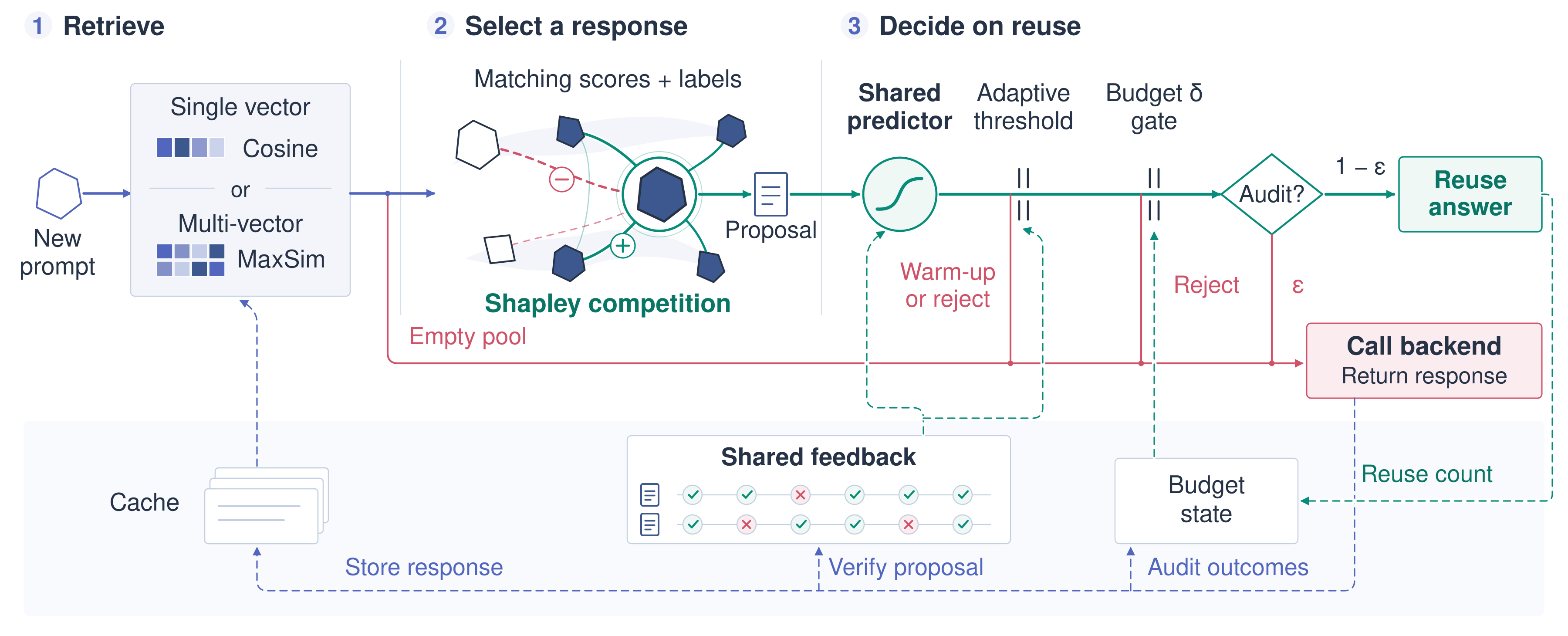}
\caption{\textbf{How \textsc{AstralCache} handles a request.} A single- or multi-vector retriever supplies candidates. Shapley competition selects a response, and the shared controller decides whether to reuse it. When the backend answers, the cache can check the proposal and share the result across entries. Dashed arrows show online updates.}
\label{fig:astralcache_framework}
\end{figure*}

Figure~\ref{fig:astralcache_framework} follows a request through \textsc{AstralCache}.

\subsection{Candidate Selection by Competition}
\label{sec:candidate_pool}
\label{sec:candidate_competition}

We retrieve entries matching the task and output format of $x$. Single-vector retrieval uses whole-prompt cosine weights $s_i$, discarding negative scores. Multi-vector retrieval sets $s_i=(1+u_i)/2$ for the segment score in Eq.~\eqref{eq:mvr_score}. If $\mathcal N(x)$ is empty or $W=\sum_{i\in\mathcal N(x)}s_i=0$, we call the backend.

Several entries may support the same answer. We capture their agreement and conflict through a utility on candidate sets.

\begin{definition}[Candidate-set utility]
\label{def:candidate_utility}
For $W>0$, let $Y_i$ denote the stored answer label of entry $i$. The utility of $S\subseteq\mathcal N(x)$ is
\begin{equation}
 U_x(S)=\sum_{i\in S}s_i+
 \sum_{\{i,j\}\subseteq S}\frac{s_i s_j}{W}
 \bigl(2\mathbf{1}\{Y_i=Y_j\}-1\bigr).
 \label{eq:competition_utility}
\end{equation}
\end{definition}
Each entry contributes its match weight. A pair adds $s_i s_j/W$ for agreement and subtracts it for conflict. The product gives close matches the most influence. We use the full pool weight $W$ for every subset.

\emph{From utility to Shapley scores.}
We average each candidate's marginal contribution~\citep{jia2019knn,wang2023tknn}. In a random ordering, $i$ contributes $s_i$ plus its interactions with earlier entries. Each $j$ precedes $i$ half the time, so Eq.~\eqref{eq:shapley_definition} splits their bonus or penalty equally.

\begin{proposition}[Exact Shapley scores]
\label{prop:exact_shapley}
Let $K=|\mathcal N(x)|$ and $M_y=\sum_{j:Y_j=y}s_j$. Given the match weights, we can compute all $K$ Shapley values and a maximizer $i^*(x)$ in $O(K)$ time using
\begin{equation}
 \phi_i=\frac{s_i}{2}+\frac{s_i M_{Y_i}}{W}-\frac{s_i^2}{2W}.
 \label{eq:exact_competition_score}
\end{equation}
\end{proposition}
We sum weights by label in one pass and select $i^*(x)\in\arg\max_i\phi_i$ in a second. Within each label, the closest match wins. Across labels, a larger share of the pool's weight can overcome a smaller individual match score (Appendices~\ref{app:exact_shapley} and~\ref{app:within_label_order}).

\subsection{Reuse Admission with Shared Feedback}
\label{sec:reuse_policy}

Two entries can win under similar conditions. When a backend call verifies one of them, its outcome can help us judge the other on its first selection (Figure~\ref{fig:motivation}(b)).

For $i=i^*(x_t)$ and $y=Y_i$, the features $z_t$ include the match and Shapley scores, prior checks, the weight share $M_y/W$ and the effective number of supporters. We also record whether a positive-weight rival label exists and the Shapley gap to its best entry.

Entries with the same task and output format share a logistic predictor. Each verified pair $(z_t,c_t)$ records whether the proposal matched the backend ($c_t=1$) or differed ($c_t=0$). The predicted probability of agreement is
\[
 \widehat p_t=f_{\psi_{t-1}}(\widetilde z_t)
 =\bigl[1+\exp\{-(w_{t-1}^{\top}\widetilde z_t+\gamma_{t-1})\}\bigr]^{-1}.
\]
The latest fit standardizes $z_t$ to $\widetilde z_t$ and supplies the weights and intercept $\psi_{t-1}=(w_{t-1},\gamma_{t-1})$.

\paragraph{From prediction to reuse.}
Across groups, we choose the lowest cutoff $\theta_{t-1}$ that keeps the estimated error rate on recent requests within $\delta$. A scored proposal passes ($G_t=1$) if $\widehat p_t\geq\theta_{t-1}$. Otherwise $G_t=0$, including during warm-up.

The gate checks the whole stream. Given an upper bound $B_{t-1}$ on past errors, it admits a passing proposal if the budget covers one more error,
\begin{equation}
 I_t=G_t\,\mathbf 1\{B_{t-1}+1\leq\delta t\},\qquad B_0=0.
 \label{eq:astral_budget_gate}
\end{equation}
To check proposals that would otherwise go unverified, we independently audit each admission with probability $\varepsilon$. With $A_t$ indicating an audit, actual reuse is $R_t=I_t(1-A_t)$. On rejection or audit, we return and store the backend response.

\paragraph{Updating the controller.}
Each check adds a training example to the shared predictor's history. To update the cutoff, we account for which proposals get checked. We verify all rejections and a fraction $\varepsilon$ of admissions, giving $\pi_t=1-I_t(1-\varepsilon)$. For each trial cutoff, we sum errors observed at or above it with weights $1/\pi_t$, multiply by $1-\varepsilon$ and divide by the window's request count (Appendix~\ref{app:text_algorithm}).

Let $E_t=1-c_t$ denote potential error, zero for an absent proposal. We count audit errors as $J_t=J_{t-1}+I_tA_tE_t$, with $J_0=0$, and update
\begin{equation}
 B_t=\min\!\left\{B_{t-1}+R_t,\frac{bJ_t+\log(1/\alpha_{\rm ctl})}{a}\right\},
 \label{eq:astral_certificate}
\end{equation}
where $a=-\tfrac12\log(1-\varepsilon)$ and $b=\log(1+\sqrt{1-\varepsilon})$. The first term allows one error per reuse. The second grows only when an audit finds a mistake. The tighter bound determines the remaining budget (Section~\ref{sec:admission_guarantees}).

\section{Theoretical Guarantees}
\label{sec:theory}

We bound the risk of selecting the wrong answer and the fraction of requests served by erroneous reuse.

\subsection{Selection Risk and Bayes Optimality}
\label{sec:selection_guarantees}

For $W>0$, let $\widehat\eta_y=M_y/W$ be label $y$'s weight share, zero for absent labels. Each positive-weight label competes through its strongest match $m_y=\max_{i:Y_i=y}s_i$. By Eq.~\eqref{eq:exact_competition_score}, its best Shapley score is
\[
 \Phi_y=m_y\left(\frac12+\widehat\eta_y-\frac{m_y}{2W}\right).
\]
When the strongest matches tie, the largest share wins. Unequal scores give one label an individual advantage.

\paragraph{Finite-pool risk.}
Given $X=x$, assume a fresh backend label $Y^\star$ in a finite space $\mathcal Y$ of size $c$ is independent of the cache and retriever. With $\eta_y(x)=\Pr(Y^\star=y\mid X=x)$, choosing $y$ incurs risk $R_x(y)=1-\eta_y(x)$. The Bayes risk is $R_x^\star=1-\max_y\eta_y(x)$. Let $m_+,m_-$ be the largest and smallest $m_y$. Define the share estimation error and relative score spread as
\begin{equation}
 e_x=\max_y|\widehat\eta_y-\eta_y(x)|,\qquad
 \rho_x=\frac{m_+-m_-}{m_++m_-}.
 \label{eq:selection_error_terms}
\end{equation}

\begin{theorem}[Finite-pool excess risk]
\label{thm:finite_pool_selection}
For the selected label $\widehat y=Y_{i^*(x)}$,
\begin{equation}
 R_x(\widehat y)-R_x^\star\leq\min\{1,\,2e_x+2\rho_x\}.
 \label{eq:finite_pool_selection}
\end{equation}
If the two largest label probabilities differ by more than $2e_x+2\rho_x$, competition selects the unique Bayes-optimal label.
\end{theorem}

If an answer leads all others in weight share by more than $2\rho_x$, it wins even when a rival has the best individual match (Appendix~\ref{app:finite_pool_selection}). When the best matches nearly tie, even a small lead in collective support can decide the outcome. Converting shares to probabilities costs at most $e_x$ each for the chosen and optimal labels. Choosing any other label over the most likely one incurs at least the gap between the two largest probabilities. Once this gap exceeds the bound, only the Bayes-optimal label can win.

\paragraph{As the cache grows.}
\label{sec:bayes_consistency}
Allow $K$ to vary with cache size $n$~\citep{cover1967nearest,stone1977consistent}. Let $h_n$ be the largest retrieved discrepancy $\sqrt{2(1-u)}$ for raw cosine or SMaxSim score $u$, and $\omega_n$ the largest variation in label probabilities within this radius. Given the query, retrieved inputs and indices, retriever and weights, let $\beta_n$ be the maximum absolute bias of a share relative to its weighted local probability, and $v_n$ the maximum share variance (Appendices~\ref{app:retrieval_locality} and~\ref{app:unified_selection}).

\begin{corollary}[Bayes consistency]
\label{cor:selection_consistency}
Under Theorem~\ref{thm:finite_pool_selection}, keep $\mathcal Y$ fixed. For either retriever, suppose that for almost every $x$,
\begin{equation}
 h_n\xrightarrow{\Pr}0,\qquad
 \omega_n+\beta_n+\sqrt{v_n}\xrightarrow{\Pr}0.
 \label{eq:selection_consistency_conditions}
\end{equation}
Then selection on a fresh query attains Bayes risk in the limit,
\begin{equation}
 \Pr\bigl(\widehat y_n(X)\ne Y^\star\bigr)\longrightarrow\mathbb E[R_X^\star].
 \label{eq:selection_consistency}
\end{equation}
\end{corollary}
As retrieved prompts approach $x$, their scores converge and $\rho_x$ vanishes. Their answers can still differ. The second condition lets pooled support recover the local answer probabilities, driving $e_x$ to zero (Appendix~\ref{app:selection_consistency}). Even an arbitrarily close neighbor provides just one answer and can retain positive excess risk (Appendix~\ref{app:strict_selection_gap}).

\subsection{Error Control over the Request Stream}
\label{sec:admission_guarantees}

The controller observes errors on audited proposals. Its goal is to control $F_t=\sum_{u=1}^t R_uE_u$, the errors among the answers it actually reuses.

The controller fixes the proposal and admission before each audit draw and updates its counters before the next request. Conditional on the pre-audit history and potential errors through $t$, an admission is audited with probability $\varepsilon$.

\begin{theorem}[Time-uniform error control]
\label{thm:prefix_error_control}
Under this protocol, for $0\leq\delta\leq1$, $0<\varepsilon<1$ and $0<\alpha_{\rm ctl}<1$, Eqs.~\eqref{eq:astral_budget_gate} and~\eqref{eq:astral_certificate} give
\begin{equation}
 \Pr\bigl(\forall t\geq1:\ F_t\leq B_t\leq\delta t\bigr)\geq1-\alpha_{\rm ctl}.
 \label{eq:prefix_error_control}
\end{equation}
\end{theorem}

An incorrect admission either surfaces in an audit ($J_t$ increases) or reaches the user ($F_t$ increases). Because the audit rate is known, the errors we observe tell us how many unchecked mistakes could have reached users. Together with the limit of one error per reuse, this yields $F_t\leq B_t$ at all times (Appendix~\ref{app:prefix_error_control}, see also \citealp{howard2020timeuniform}).

The gate reserves room for one more error before admission, ensuring $B_t\leq\delta t$. The predictor and threshold can adapt as new feedback arrives. The same guarantee covers the error rate $F_t/t$ over all requests at every prefix, including a stopping time chosen from the audit history.

\section{Experiments}
\label{sec:experiments}

We evaluate six methods on seven text benchmarks. Offline replay follows each cache from the first few thousand requests to the end of streams as long as 630,000 requests. We then run the methods with a 70B model to measure how much serving time they save.

\paragraph{Workloads.}
Four workloads come from the vCache benchmark~\citep{schroeder2026vcache}. \emph{Classification} covers reviews, products and questions. \emph{Arena} contains open-ended prompts, \emph{Search} groups queries by intent, and \emph{Combo} interleaves classification tasks with Arena prompts.

We add three benchmarks that vary in both scale and label diversity. \emph{Yelp Polarity} asks for the sentiment of a review, \emph{AG News} assigns an article to one of four topics, and \emph{DBpedia} assigns an entity to one of 14 classes. Yelp Polarity and DBpedia together contribute over 1.2 million requests.

\paragraph{Methods.}
GPTCache~\citep{bang2023gptcache} reuses the nearest response at a cosine score of at least $0.99$. vCache fits a reuse policy for each entry. MVR-cache~\citep{noshad2026mvrcache} applies this policy to matches between prompt segments. Surplus~\citep{cui2026surplus} pools checks across related entries to estimate the risk of reusing the nearest match. We implement Surplus from its published algorithm.

\textsc{AstralCache} uses the same single-vector representation as vCache. \textsc{AstralCache} + MVR uses the segmenter, encoder and matching function of MVR-cache. Both variants select an answer by competition and share verification feedback across entries.

\begin{table}[ht]
\centering
\caption{\textbf{Requests per benchmark.} Counts before and after setting aside examples for the segmenter.}
\label{tab:replay_streams}
\small
\renewcommand{\arraystretch}{1.07}
\begin{tabular*}{\columnwidth}{@{\extracolsep{\fill}}lrr@{}}
\toprule
Workload & Original & Common test\\
\midrule
Classification & 45,000 & 41,499\\
Arena & 60,000 & 56,492\\
Search & 150,000 & 146,491\\
Combo & 27,500 & 24,000\\
AG News & 127,600 & 127,600\\
Yelp Polarity & 598,000 & 598,000\\
DBpedia & 630,000 & 630,000\\
\midrule
Total & 1,638,100 & 1,624,082\\
\bottomrule
\end{tabular*}
\end{table}

\begin{figure*}[!t]
  \centering
  \includegraphics[page=1,width=\textwidth]{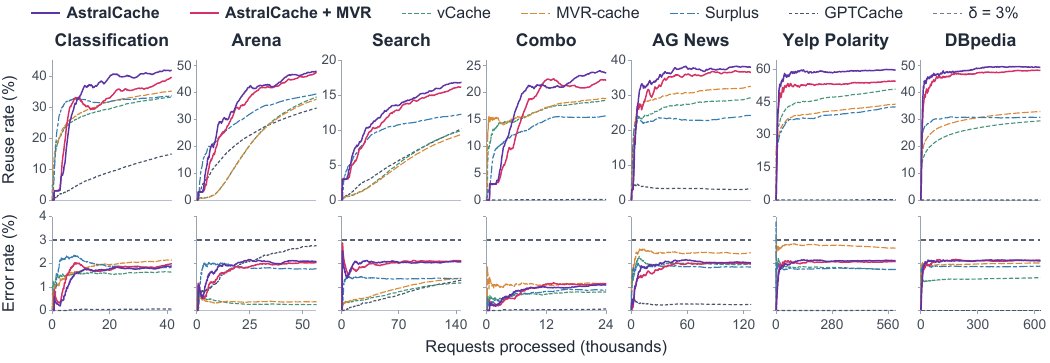}\par
  \caption{\textbf{Offline replay at a 3\% error budget.} The top and bottom rows show total and erroneous reuses, respectively, as percentages of requests processed so far. The dashed line marks the budget on each common stream.}
  \label{fig:heldout_replay}
\end{figure*}

\paragraph{Two replay settings.}
The single-vector methods can start from the first request. Multi-vector retrieval first needs examples to learn where to segment a prompt. This difference determines which requests are available for evaluation (Table~\ref{tab:replay_streams}).

\emph{Original streams.} We replay the full sequence with the four single-vector methods. This preserves the early requests that populate the cache and supply its first verification outcomes.

\emph{Common test streams.} On each vCache workload, we reserve about 3,000 requests for training the segmenter and 500 for validation. All six methods process the remaining requests in the same order. On the three new workloads, we transfer the frozen Classification segmenter, so all requests are available for both settings. Each method starts with an empty cache and updates it according to its own policy.

\paragraph{Evaluation.}
Across the seven common streams we replay 1.62 million requests at nine error budgets from $1\%$ to $5\%$ in steps of $0.5$ percentage points. We score each reuse against the recorded response or the benchmark's equivalence annotations. The cache receives feedback only when it calls the backend. Appendix~\ref{app:setup} describes the encoders, responses and matching rules.

After $t$ requests, $H_t$ reuses and $F_t$ erroneous reuses give a \emph{reuse rate} of $H_t/t$, a \emph{correct reuse rate} of $(H_t-F_t)/t$ and an \emph{error rate} of $F_t/t$. Correct reuse measures the fraction of all requests for which the cache saves a call and returns a matching answer.

Algorithm~\ref{alg:request} summarizes a single request. In replay, a call reveals the recorded response. In live serving, the same branch invokes the language model. Appendix~\ref{app:text_algorithm} gives the full update rules.

\begin{algorithm}[H]
\small
\caption{\textsc{AstralCache} for request $x_t$}\label{alg:request}
\begin{algorithmic}[1]
\STATE \textcolor{acRetrieval}{\textbf{Retrieval.}} Retrieve comparable entries for $x_t$ and compute their matching weights $s_i$.
\STATE \textcolor{acCompetition}{\textbf{Competition.}} If $\sum_i s_i>0$, sum weights by label and select $i^* \in \arg\max_i \phi_i$ by Eq.~\eqref{eq:exact_competition_score}.
\STATE \textcolor{acAdmission}{\textbf{Admission.}} Score the proposal with the shared predictor. If no score is available, set $I_t=0$.
\STATE Otherwise admit if $\widehat p_t\ge\theta_{t-1}$ and $B_{t-1}+1\le\delta t$.
\STATE Audit an admitted proposal with probability $\varepsilon$.
\IF{admitted and unaudited}
  \STATE Reuse the selected answer.
\ELSE
  \STATE Serve and store the backend response. Verify any proposal and share its outcome.
\ENDIF
\STATE Update $J_t$, the bound $B_t$ and the threshold window.
\end{algorithmic}
\end{algorithm}

\newpage
\subsection{Offline Replay}
\label{sec:offline_replay}

At a $3\%$ error budget, \textbf{both variants lead all four baselines in reuse and correct reuse on every benchmark} (Figure~\ref{fig:heldout_replay}). For each workload we compare against the strongest baseline on each metric. Across the two variants, the gains range from $3.48$ to $16.45$ percentage points in reuse and from $3.13$ to $16.36$ points in correct reuse.

\paragraph{How reuse grows with the cache.}
The first few thousand requests give the cache its earliest checks. On DBpedia, Surplus leads after 3,000 requests with $17.30\%$ reuse. By request 10,000, the best baseline reaches $24.66\%$, while \textsc{AstralCache} reaches $37.43\%$ and \textsc{AstralCache} + MVR reaches $30.21\%$. Both retain their lead for the remaining 620,000 requests.

Once these curves flatten, even a steady gap in rates means a growing difference in the number of calls saved. By the end of DBpedia, \textsc{AstralCache} serves $49.41\%$ of requests from cache, compared with $32.97\%$ for MVR-cache. Over 630,000 requests, this amounts to 103,608 additional reuses and a net gain of 103,077 correct reuses.

On six benchmarks, both variants lead every baseline in cumulative reuse from request 20,000 onward. On Search they do so from request 28,000 onward. The advantage persists as the cache grows, from the last few thousand requests of Combo to the last half million reviews on Yelp Polarity.

\paragraph{More reuse with fewer errors.}
On Yelp Polarity, the two rows of Figure~\ref{fig:heldout_replay} move in opposite directions. With the same multi-vector retriever, \textsc{AstralCache} + MVR raises correct reuse from $41.30\%$ to $52.45\%$ and lowers the error rate from $2.66\%$ to $2.08\%$ relative to MVR-cache. In practical terms, the cache answers about 111 more requests correctly and makes about six fewer errors per thousand requests. Classification and AG News show the same combination of gains.

\begin{table*}[!t]
\centering
\caption{\textbf{End-to-end serving on Classification with Llama-3.3-70B-Instruct.} We report reuse, calls including audits, and elapsed time for 41,499 requests. Dashed lines mark the budgets for the cumulative error rates below.}
\label{tab:live_serving}
\begingroup
\setlength{\tabcolsep}{2.4pt}
\renewcommand{\arraystretch}{1.17}
\small
\newcommand{\livemetrics}{\shortstack{Reuse\\(\%)$\uparrow$} & \shortstack{LLM\\calls$\downarrow$} & \shortstack{Time\\(min)$\downarrow$}}
\begin{tabular*}{\linewidth}{@{\extracolsep{\fill}}lrrr@{\hskip 11pt}rrr@{\hskip 11pt}rrr@{}}
\toprule
&\multicolumn{3}{c}{\textbf{3\% budget}}&\multicolumn{3}{c}{\textbf{4\% budget}}&\multicolumn{3}{c}{\textbf{5\% budget}}\\
\cmidrule(lr){2-4}\cmidrule(lr){5-7}\cmidrule(lr){8-10}
Method & \livemetrics & \livemetrics & \livemetrics\\
\midrule
GPTCache & 14.81 & 35,352 & 129.59 & 14.81 & 35,352 & 129.59 & 14.81 & 35,352 & 129.59\\
vCache & 38.94 & 25,341 & 101.33 & 41.99 & 24,072 & 97.58 & 44.60 & 22,992 & 93.60\\
MVR-cache & 41.22 & 24,394 & 114.55 & 43.68 & 23,373 & 110.68 & 47.15 & 21,933 & 105.73\\
Surplus & 42.71 & 23,775 & 97.77 & 47.52 & 21,781 & 86.63 & 50.80 & 20,417 & 81.55\\
\midrule
AstralCache & \textbf{49.93} & \textbf{20,778} & \textbf{83.92} & \textbf{54.27} & \textbf{18,978} & \textbf{79.07} & \textbf{54.69} & \textbf{18,803} & \textbf{79.28}\\
AstralCache + MVR & 45.75 & 22,513 & 118.35 & 49.59 & 20,920 & 112.96 & 52.33 & 19,781 & 108.56\\
\bottomrule
\end{tabular*}
\endgroup
\par\smallskip
\includegraphics[page=2,width=\linewidth]{astral_results_dec16.pdf}
\end{table*}

\paragraph{Sharing feedback across entries.}
Search helps distinguish selection from admission. All cached responses carry the same placeholder label, and the evaluator checks whether two queries share an intent. With a single label, Shapley scores preserve the order of the matching scores in any fixed pool (Appendix~\ref{app:within_label_order}). The controller can still learn from earlier checks of other entries. A match can benefit from this history on its first selection. Correct reuse rises from $8.80\%$ with vCache to $14.80\%$ with \textsc{AstralCache} and from $8.01\%$ with MVR-cache to $14.05\%$ with \textsc{AstralCache} + MVR.

Arena illustrates why a cache can miss many opportunities even with accurate matches. At a $3\%$ budget, vCache and MVR-cache end at error rates of just $0.25\%$ and $0.37\%$. Both \textsc{AstralCache} variants use about two percentage points of the budget. They correctly serve more than $45\%$ of requests from cache, up from $38.11\%$ and $37.17\%$ for the corresponding baselines. Across all 42 runs of our two variants at this budget, the highest error rate at any prefix is $2.90\%$, reached on Search with multi-vector retrieval.

\paragraph{Across budgets and streams.}
In all 63 combinations of workload and budget, each variant improves correct reuse over its counterpart with the same retrieval representation. Both variants exceed all four baselines in \textbf{61 of 63} comparisons on the common streams (Appendix~\ref{app:offline}). On the original streams (Appendix~\ref{app:original}) at $3\%$, single-vector \textsc{AstralCache} leads all three baselines in correct reuse on every workload. On Classification, its lead over Surplus grows from $8.13$ points on the common stream to $10.10$ on the full stream.

\newpage
\subsection{End-to-End Serving}
\label{sec:live_serving}

We serve the common Classification stream with Llama-3.3-70B-Instruct on vLLM. Each request is encoded on arrival. We time all six methods from the first request to the last update, including retrieval, cache decisions, generation and logging. We generate reference answers and score the runs separately.

\textbf{Single-vector \textsc{AstralCache} leads on all three metrics at every budget} (Table~\ref{tab:live_serving}). At $3\%$, it serves nearly half the requests from cache. Compared with Surplus, it saves about 3,000 calls and cuts serving time by $14.2\%$. Correct reuse accounts for $6.95$ of the $7.22$ percentage points gained in total reuse.

\paragraph{Reuse on the first selection.}
When an entry first wins, the controller can measure support from its neighbors and draw on past checks of similar proposals. At $4\%$, entries with no prior checks as candidates account for $41.23\%$ of correct reuses with single vectors and $39.22\%$ with multiple vectors. These calls are saved before the entry accumulates any local evidence.

\paragraph{Errors early in the stream.}
At a $3\%$ budget, MVR-cache reaches a mean error rate of $4.92\%$ after 806 requests and ends at $2.03\%$. With the same retriever, \textsc{AstralCache} + MVR keeps the mean rate below $1.89\%$ throughout and saves 1,881 calls. Both variants stay within budget at every prefix in all 18 live runs.

\paragraph{From fewer calls to shorter runs.}
Moving from $3\%$ to $4\%$ lets single-vector \textsc{AstralCache} avoid about 1,800 more calls and finish nearly five minutes earlier. Raising the budget to $5\%$ saves another 174 calls with little change in time. The fastest setting, $4\%$, takes 79.07 minutes on average.

The time saved per avoided call varies with the retriever. At $4\%$, single-vector \textsc{AstralCache} saves 5,095 calls and 18.51 minutes relative to vCache. With multi-vector retrieval, \textsc{AstralCache} + MVR saves 2,454 calls relative to MVR-cache, while the full run takes 2.28 minutes longer. The single-vector configuration combines the highest reuse with the shortest serving time on this task.

\section{Conclusion}
\label{sec:conclusion}

A cache entry can be useful long before it has a verification history of its own. \textsc{AstralCache} draws on neighboring answers to select a proposal and on checks of other entries to decide when to reuse it. We compute exact Shapley scores in linear time after retrieval and establish conditions for Bayes optimal selection. Random audits support a high-probability error bound that holds at every prefix of the request stream.

Across seven benchmarks, sharing evidence improves correct reuse with both retrieval representations. In live serving, the same principle lets a cache act on an entry's first selection, saving calls to a 70B model and reducing end-to-end time with single-vector retrieval.

\clearpage
\bibliography{example_paper,astral_appendix_refs}
\bibliographystyle{icml2025}

\newpage
\appendix
\onecolumn

\section*{Appendix Contents}
\newcommand{\appentry}[2]{\noindent\hyperref[#1]{\textbf{\ref*{#1}}\quad #2\dotfill\pageref*{#1}}\par}
\appentry{app:notation}{Notation}
\appentry{app:astral_proofs}{Proofs}
\appentry{app:replay_details}{Experimental Setup and Results}
\hspace*{1.7em}\hyperref[app:setup]{Baselines and settings}\qquad
\hyperref[app:offline]{Common test streams}\qquad
\hyperref[app:original]{Original streams}\qquad
\hyperref[tab:live_serving]{End-to-end results}\par
\appentry{app:text_algorithm}{Online Text Algorithm}
\appentry{app:related-work}{Extended Related Work}
\medskip
\section{Notation}\label{app:notation}
\subsection{Symbol Table}\label{app:symbols}
\begin{center}
\renewcommand{\arraystretch}{1.11}
\begin{tabular*}{\linewidth}{@{\extracolsep{\fill}}lp{.72\linewidth}@{}}
\toprule Symbol & Meaning\\\midrule
\multicolumn{2}{@{}l}{\emph{Retrieval and candidate selection}}\\
$x_t,\ r(x_t)$ & Incoming request and its backend response.\\
$C,\ D,\ O(x_i)$ & Cached prompts, stored entries, and verification history of entry $i$.\\
$E(x),\ V_\Theta(x)$ & Whole-prompt embedding and sequence of learned-segment embeddings.\\
$\mathcal N(x),\ K,\ K_{\max}$ & Retrieved indices, pool size, and retrieval cap.\\
$s_i,\ Y_i$ & Nonnegative match weight and stored response label of candidate $i$.\\
$W,\ M_y$ & Total match weight in the pool and weight carried by label $y$.\\
$U_x(S),\ \phi_i,\ i^*(x)$ & Utility of a candidate subset, Shapley score of entry $i$, and selected index.\\
\addlinespace
\multicolumn{2}{@{}l}{\emph{Selection risk}}\\
$\eta_y(x),\ \widehat\eta_y$ & Conditional backend label probability and its estimate $M_y/W$.\\
$R_x(y),\ R_x^\star$ & Error probability of proposing $y$ and minimum attainable error at $x$.\\
$m_y,\ e_x,\ \rho_x$ & Strongest match for label $y$, largest label-probability estimation error, and relative spread of the strongest matches.\\
$h_n,\ \omega_n,\ \beta_n,\ v_n$ & Retrieval radius, local probability variation, maximum conditional bias magnitude, and maximum conditional variance of the weight shares.\\
\addlinespace
\multicolumn{2}{@{}l}{\emph{Admission, verification, and accounting}}\\
$z_t,\ \widehat p_t,\ \theta_{t-1}$ & Proposal features, predicted probability of agreement, and current cutoff.\\
$G_t,\ I_t,\ A_t,\ R_t$ & Indicators for passing the predictor, admission through the budget gate, random audit, and actual reuse.\\
$c_t,\ E_t,\ \pi_t$ & Proposal correctness, potential error, and probability of verification.\\
$H_t,\ F_t,\ J_t$ & Cumulative hits, erroneous hits, and errors observed on random audits.\\
$\delta,\ \varepsilon,\ \alpha_{\rm ctl}$ & Error budget per processed request, audit probability on admission, and failure probability of the prefix guarantee.\\
$B_t$ & Upper certificate for the number of erroneous reuses through request $t$.\\
\bottomrule
\end{tabular*}
\end{center}
\clearpage

\section{Proofs}
\label{app:astral_proofs}

Throughout, $\mathcal N=\mathcal N(x)$, $s_i\geq0$,
and $W=\sum_{i\in\mathcal N}s_i>0$.
All random quantities and suprema are assumed measurable.

\subsection{Proof of Exact Shapley Valuation}
\label{app:exact_shapley}

\begin{proof}
Keep $W$ fixed across coalitions. The absolute pair contributions in the entire pool sum to $\sum_{i<j}s_is_j/W=(W^2-\sum_i s_i^2)/(2W)\le W/2$.
In a uniformly random ordering, each $j\neq i$ precedes
$i$ with probability $1/2$.
Taking the expected marginal contribution gives
\[
    \begin{aligned}
    \phi_i
    &=
    s_i+\frac{s_i}{2W}
    \sum_{j\neq i}s_j
    \bigl(2\mathbf1\{Y_i=Y_j\}-1\bigr)\\
    &=
    s_i+\frac{s_i}{2W}
    \bigl(2M_{Y_i}-W-s_i\bigr)\\
    &=
    \frac{s_i}{2}
    +\frac{s_iM_{Y_i}}{W}
    -\frac{s_i^2}{2W}.
    \end{aligned}
\]
One pass computes the label masses $M_y$.
A second evaluates all $K$ values and their maximum,
using $O(K)$ arithmetic after retrieval scoring.
\end{proof}

\subsection{Proof of Within-Label Ordering}
\label{app:within_label_order}

\begin{proof}
For distinct candidates $i,j$ with $Y_i=Y_j=y$,
\[
    \phi_i-\phi_j
    =
    (s_i-s_j)
    \left(
    \frac12+\frac{M_y}{W}
    -\frac{s_i+s_j}{2W}
    \right).
\]
Since $M_y\geq s_i+s_j$, the factor in parentheses is
positive.
Hence $\phi_i\geq\phi_j$ if and only if $s_i\geq s_j$.
\end{proof}

\subsection{Proof of Theorem~\ref{thm:finite_pool_selection}}
\label{app:finite_pool_selection}

\begin{proof}
Let $\mathcal Y_+=\{y:M_y>0\}$.
For $s_i>0$,
$\phi_i\geq s_i/2+s_i^2/(2W)>0$,
whereas $s_i=0$ gives $\phi_i=0$.
Thus $\widehat y\in\mathcal Y_+$.
By within-label ordering, the largest score for label $y$ is
\[
    \Phi_y
    =
    m_y\left(
    \frac12+\widehat\eta_y-\frac{m_y}{2W}
    \right).
\]

Choose $j\in\arg\max_y\widehat\eta_y$ and let
$k=\widehat y$.
If $\widehat\eta_j>\widehat\eta_k$, then $j\neq k$ and
$\Phi_k\geq\Phi_j$ gives
\[
    \begin{aligned}
    \widehat\eta_j-\widehat\eta_k
    &\leq
    \frac{m_k-m_j}{m_k+m_j}\\
    &\quad\cdot
    \left(
    1+\widehat\eta_k+\widehat\eta_j
    -\frac{m_k+m_j}{W}
    \right).
    \end{aligned}
\]
Since
\[
    \frac{m_k+m_j}{W}
    \leq\widehat\eta_k+\widehat\eta_j\leq1,
\]
the parenthesized factor lies in $[1,2]$.
Therefore $m_k>m_j$ and
\[
    \widehat\eta_j-\widehat\eta_k
    \leq
    2\frac{m_k-m_j}{m_k+m_j}
    \leq2\rho_x.
\]
The same bound holds when
$\widehat\eta_j=\widehat\eta_k$.

For $y^\star\in\arg\max_y\eta_y(x)$,
\[
    \begin{aligned}
    R_x(\widehat y)-R_x^\star
    &=
    \eta_{y^\star}(x)-\eta_k(x)\\
    &\leq
    2e_x+\widehat\eta_{y^\star}-\widehat\eta_k\\
    &\leq
    2e_x+\widehat\eta_j-\widehat\eta_k\\
    &\leq2e_x+2\rho_x.
    \end{aligned}
\]
This also covers absent labels, for which
$\widehat\eta_y=0$.
Taking the minimum with the trivial bound $1$ proves
the theorem.
\end{proof}

\subsection{Retrieval Locality for Both Representations}
\label{app:retrieval_locality}

To relate both terms to retrieval, let \(u_{\mathcal R}(x,x')\) be the raw cosine or SMaxSim score for retriever \(\mathcal R\), and define
\begin{equation}
 d_{\mathcal R}(x,x')=\sqrt{2(1-u_{\mathcal R}(x,x'))}.
 \label{eq:retrieval_discrepancy}
\end{equation}
For unit single-vector embeddings this is Euclidean distance. For unit segment embeddings \(U=(u_a)\), \(V=(v_b)\), write \(D(U,V)=|U|^{-1}\sum_a\min_b\|u_a-v_b\|_2^2\). Then
\begin{equation}
 d_{\rm MV}^2(x,x')=\tfrac12\{D(U,V)+D(V,U)\}.
 \label{eq:mvr_discrepancy_identity}
\end{equation}
Thus a small discrepancy requires good segment matches in both directions on average. Let \(h\) be the largest discrepancy among the retrieved candidates. For \(h<\sqrt2\), both the raw weights and the rescaled MVR weights in Section~\ref{sec:candidate_pool} satisfy
\begin{equation}
 1-h^2/2\leq s_i\leq 1,\qquad \rho_x\leq h^2/(4-h^2).
 \label{eq:local_score_balance}
\end{equation}

\begin{proof}
For unit vectors,
\[
    \|u-v\|_2^2=2(1-\langle u,v\rangle).
\]
Hence
$d_{\mathrm{SV}}(x,x')=\|E(x)-E(x')\|_2$.
For MVR, applying the same identity in both directions yields
\[
    \begin{aligned}
    d_{\mathrm{MV}}^2(x,x')
    &=
    2-\frac1m\sum_a\max_b\langle u_a,v_b\rangle\\
    &\quad-\frac1n\sum_b\max_a\langle u_a,v_b\rangle\\
    &=
    \frac1{2m}\sum_a\min_b\|u_a-v_b\|_2^2\\
    &\quad+
    \frac1{2n}\sum_b\min_a\|u_a-v_b\|_2^2.
    \end{aligned}
\]
For either retriever, $d_{\mathcal R}(x,x_i)\leq h<\sqrt2$
implies that the raw similarity lies in $[1-h^2/2,1]$.
The single-vector weight equals this positive raw score.
For a raw multi-vector score $u$ in this interval, $(1+u)/2\in[u,1]$,
so the same lower and upper bounds hold for the competition weight $s_i$.
Thus
\[
    \rho_x
    \leq
    \frac{1-(1-h^2/2)}{1+(1-h^2/2)}
    =
    \frac{h^2}{4-h^2}.
\]
\end{proof}

\subsection{Local Selection Risk for Both Retrievers}
\label{app:unified_selection}

A small radius limits score imbalance. To learn the right label, nearby queries must also have similar answer distributions. Measure their variation by
\begin{equation}
 \omega_{\mathcal R,x}(h)=\sup_{d_{\mathcal R}(x,x')\leq h}\max_y|\eta_y(x')-\eta_y(x)|.
 \label{eq:local_posterior_variation}
\end{equation}
Let \(\mathcal G\) fix the query, retrieved inputs and indices, trained retriever and weights. Set \(w_i=s_i/W\), \(\mu_y=\mathbb E[\widehat\eta_y\mid\mathcal G]\), and \(\eta_y^{\rm loc}=\sum_iw_i\eta_y(x_i)\). Define
\begin{equation}
 \beta=\max_y|\mu_y-\eta_y^{\rm loc}|,\qquad
 v=\max_y\operatorname{Var}(\widehat\eta_y\mid\mathcal G).
 \label{eq:cache_bias_variance}
\end{equation}
Here \(\beta\) captures bias from which entries reach the cache and the retrieved pool. The variance \(v\) allows their labels to be dependent.

\begin{corollary}[Local selection risk]
\label{cor:unified_selection}
Under Theorem~\ref{thm:finite_pool_selection}, suppose all candidates have discrepancy at most \(h<\sqrt2\) and satisfy the weight bounds in Eq.~\eqref{eq:local_score_balance}. For \(0<\alpha<1\), write \(\omega=\omega_{\mathcal R,x}(h)\) and set
\begin{equation}
 \Lambda_\alpha(x)=2\bigl(\omega+\beta+\sqrt{cv/\alpha}+h^2/(4-h^2)\bigr).
 \label{eq:unified_selection_bound}
\end{equation}
With conditional probability at least \(1-\alpha\) given \(\mathcal G\),
\begin{equation}
 R_x(\widehat y)-R_x^\star\leq\min\{1,\Lambda_\alpha(x)\}.
 \label{eq:unified_selection_risk}
\end{equation}
On this event, if the two largest posterior probabilities differ by more than \(\Lambda_\alpha(x)\), the selector chooses the unique Bayes-optimal label.
\end{corollary}

\begin{proof}
Let $\mu_y=\mathbb E[\widehat\eta_y\mid\mathcal G]$ and
$T=\max_y|\widehat\eta_y-\mu_y|$.
Decompose
\[
    \begin{aligned}
    \widehat\eta_y-\eta_y(x)
    &=
    (\widehat\eta_y-\mu_y)\\
    &\quad+
    \left(\mu_y-\sum_iw_i\eta_y(x_i)\right)\\
    &\quad+
    \sum_iw_i\bigl(\eta_y(x_i)-\eta_y(x)\bigr).
    \end{aligned}
\]
By the definitions of $\beta$ and
$\omega_{\mathcal R,x}(h)$,
\[
    e_x\leq T+\beta+\omega_{\mathcal R,x}(h).
\]
Conditional Chebyshev and a union bound give, for $u>0$,
\[
    \Pr(T>u\mid\mathcal G)\leq\frac{cv}{u^2}.
\]
Taking $u=\sqrt{cv/\alpha}$ when $v>0$ gives
$T\leq\sqrt{cv/\alpha}$ with conditional probability
at least $1-\alpha$.
For $v=0$, $T=0$ almost surely.
On this event,
\[
    \begin{aligned}
    R_x(\widehat y)-R_x^\star
    &\leq2e_x+2\rho_x\\
    &\leq
    2\omega_{\mathcal R,x}(h)+2\beta
    +2\sqrt{\frac{cv}{\alpha}}
    +\frac{2h^2}{4-h^2}\\
    &=\Lambda_\alpha(x).
    \end{aligned}
\]

Let $\Delta(x)=\eta_{(1)}(x)-\eta_{(2)}(x)$.
If $\Delta(x)>\Lambda_\alpha(x)$, then
\[
    \widehat y\neq y^\star
    \quad\Longrightarrow\quad
    R_x(\widehat y)-R_x^\star
    \geq\Delta(x)>\Lambda_\alpha(x).
\]
Thus $\widehat y=y^\star$ on the same event, proving
the recovery statement.
\end{proof}

\paragraph{Conditionally independent labels.}
For
$K_{\mathrm{eff}}=1/\sum_iw_i^2$,
weighted Hoeffding and a union bound give
\[
    \Pr(T>u\mid\mathcal G)
    \leq2c\exp(-2K_{\mathrm{eff}}u^2).
\]
Taking
$u=\sqrt{\log(2c/\alpha)/(2K_{\mathrm{eff}})}$
in the same argument yields, with conditional probability
at least $1-\alpha$,
\[
    \begin{aligned}
    R_x(\widehat y)-R_x^\star
    \leq{}&
    2\omega_{\mathcal R,x}(h)+2\beta\\
    &+\sqrt{\frac{2\log(2c/\alpha)}{K_{\mathrm{eff}}}}
    +\frac{2h^2}{4-h^2}.
    \end{aligned}
\]

\subsection{Proof of Corollary~\ref{cor:selection_consistency}}
\label{app:selection_consistency}

\begin{proof}
Fix $x$ satisfying
Equation~\eqref{eq:selection_consistency_conditions}
and work conditional on $X=x$.
Set
\[
    T_n=\max_y
    \left|
    \widehat\eta_{y,n}
    -\mathbb E[\widehat\eta_{y,n}\mid\mathcal G_n]
    \right|.
\]
Since $0\leq v_n\leq1/4$ and $v_n\xrightarrow{\Pr}0$,
we have $\mathbb E[v_n]\to0$.
Therefore, for every $u>0$,
\[
    \Pr(T_n>u)
    \leq\frac{c\,\mathbb E[v_n]}{u^2}
    \longrightarrow0.
\]
The preceding decomposition gives
\[
    e_{x,n}
    \leq T_n+\beta_n+\omega_{\mathcal R_n,x}(h_n)
    \xrightarrow{\Pr}0.
\]
Also,
$\rho_{x,n}\leq h_n^2/(4-h_n^2)\xrightarrow{\Pr}0$.
Theorem~\ref{thm:finite_pool_selection} now gives
\[
    R_x(\widehat y_n(x))-R_x^\star
    \xrightarrow{\Pr}0.
\]
The excess risk lies in $[0,1]$, so its conditional
expectation also tends to zero.
By dominated convergence over $X$ and conditional
independence of $Y^\star$,
\[
    \begin{aligned}
    &\Pr(\widehat y_n(X)\neq Y^\star)
    -\mathbb E[R_X^\star]\\
    &\qquad=
    \mathbb E\!\left[
    R_X(\widehat y_n(X))-R_X^\star
    \right]\longrightarrow0.
    \end{aligned}
\]
\end{proof}

\subsection{A Strict Risk Gap for Maximum Similarity}
\label{app:strict_selection_gap}

Consider a query at \((1,0)\) and cached unit vectors with angles drawn independently and uniformly from \([-\vartheta_0,\vartheta_0]\), where \(0<\vartheta_0<\pi/2\). Let the cached labels and the reference be independent \(\mathrm{Bernoulli}(p)\) draws with \(1/2<p<1\), independent of the angles. As retrieval concentrates near the query, the closest entry still carries just one noisy label. A growing neighborhood, however, reveals which label is more likely. For the \(K_n\) nearest entries out of \(n\), with \(K_n\to\infty\) and \(K_n/n\to0\), the risks averaged over the cache satisfy
\begin{equation}
 \overline R_{{\rm sim},n}=2p(1-p),\qquad
 \overline R_{{\rm Sh},n}\longrightarrow1-p.
 \label{eq:strict_selection_risks}
\end{equation}
Thus the limiting gain in this example is strictly positive:
\begin{equation}
 \overline R_{{\rm sim},n}-\overline R_{{\rm Sh},n}\longrightarrow(1-p)(2p-1)>0.
 \label{eq:strict_selection_gap}
\end{equation}

\begin{proof}
In the construction,
$s_i=\cos\Theta_i\geq\cos\vartheta_0>0$.
The maximum-similarity index depends only on the embeddings.
Its label and the reference label are independent
$\operatorname{Bernoulli}(p)$ variables, so
\[
    \overline R_{\mathrm{sim},n}
    =
    p(1-p)+(1-p)p
    =
    2p(1-p).
\]

Every neighborhood of the query has positive sampling
probability.
The law of large numbers and $K_n/n\to0$ therefore give
$h_n\to0$ almost surely.
Conditional on the embeddings, the retrieved labels remain
independent, with
\[
    \begin{aligned}
    \beta_n&=\omega_{\mathrm{SV},x}(h_n)=0,\\
    v_n
    &=p(1-p)\sum_{i\in\mathcal N_n}w_i^2\\
    &\leq
    \frac{p(1-p)}
    {K_n\cos^2\vartheta_0}
    \longrightarrow0.
    \end{aligned}
\]
Pointwise consistency and the positive posterior gap
$2p-1$ imply $\Pr(\widehat y_n=0)\to0$.
Hence
\[
    \begin{aligned}
    \overline R_{\mathrm{Sh},n}
    &=
    (1-p)+(2p-1)\Pr(\widehat y_n=0)\\
    &\longrightarrow1-p,
    \end{aligned}
\]
and
\[
    \overline R_{\mathrm{sim},n}
    -\overline R_{\mathrm{Sh},n}
    \longrightarrow(1-p)(2p-1)>0.
\]
\end{proof}

\subsection{Proof of Theorem~\ref{thm:prefix_error_control}}
\label{app:prefix_error_control}

\begin{proof}
Let $\mathcal F_t^{-}$ contain all pre-audit information
and potential errors up to time $t$.
Let $(\mathcal F_t)$ be the corresponding post-request
filtration, with
$\mathcal F_{t-1}\subseteq\mathcal F_t^{-}\subseteq\mathcal F_t$.
For the proof, extend the audit coin to rejected requests by an independent draw. Its value there vanishes from every update since $I_t=0$. The fresh-coin assumption gives
\[
    \Pr(A_t=1\mid\mathcal F_t^{-})=\varepsilon.
\]
Set $M_t=\exp(aF_t-bJ_t)$ and $M_0=1$.
Then
\[
    \frac{M_t}{M_{t-1}}
    =
    \exp\!\left(
    I_tE_t[a(1-A_t)-bA_t]
    \right).
\]
This ratio equals one when $I_tE_t=0$.
Otherwise its conditional mean is
\[
    \begin{aligned}
    (1-\varepsilon)e^a+\varepsilon e^{-b}
    &=
    \sqrt{1-\varepsilon}
    +\frac{\varepsilon}{1+\sqrt{1-\varepsilon}}\\
    &=1.
    \end{aligned}
\]
By the tower property, $(M_t)$ is a nonnegative martingale.
Writing
\[
    C_t=\frac{bJ_t+\log(1/\alpha_{\mathrm{ctl}})}{a},
\]
Ville's maximal inequality for nonnegative martingales~\citep{howard2020timeuniform} yields
\[
    \Pr\bigl(\forall t\geq1:\ F_t\leq C_t\bigr)
    \geq1-\alpha_{\mathrm{ctl}}.
\]

On this event, $F_0=B_0=0$ and induction gives
\[
    F_t
    =F_{t-1}+R_tE_t
    \leq B_{t-1}+R_t.
\]
Combining this inequality with \(F_t\le C_t\) gives \(F_t\le\min\{B_{t-1}+R_t,C_t\}=B_t\).
Separately, the budget gate gives by induction
\[
    B_t\leq
    \begin{cases}
    B_{t-1}\leq\delta(t-1)\leq\delta t,
        & I_t=0,\\
    B_{t-1}+1\leq\delta t,
        & I_t=1.
    \end{cases}
\]
Both inequalities therefore hold at every prefix on the same event of probability at least \(1-\alpha_{\rm ctl}\), as claimed.
\end{proof}

\clearpage
\section{Experimental Setup and Results}
\label{app:replay_details}
\subsection{Baselines and Settings}\label{app:setup}

\paragraph{Retrieval and feedback.}
We use cosine similarity for single vectors and bidirectional SMaxSim over BGE-base-en-v1.5 segment embeddings for multi-vector retrieval. The two \textsc{AstralCache} variants compare up to 64 candidates, use normalized cached answers as labels, and insert the response after each backend call. Checks are shared within a task and output format. vCache and MVR-cache fit their policies from the selected entry's own history. GPTCache applies a fixed threshold to the nearest match. We use the static policy from the vCache benchmark for GPTCache.

\begin{table}[!ht]
\centering
\caption{Offline responses and matching rules. The encoder column specifies single-vector retrieval.}
\label{tab:replay_labels}
\small\renewcommand{\arraystretch}{1.15}
\begin{tabular*}{\linewidth}{@{\extracolsep{\fill}}lllp{.32\linewidth}@{}}
\toprule
Workload & Encoder & Response source & Matching rule\\
\midrule
Classification & GTE-large-en-v1.5 & Llama-3-8B & Normalized answer\\
Arena & E5-large-v2 & GPT-4o-mini & Annotated group\\
Search & GTE-large-en-v1.5 & Shared placeholder & Query intent\\
Combo & GTE-large-en-v1.5 & Llama-3-8B & Annotated group if present, otherwise normalized answer\\
AG News & GTE-large-en-v1.5 & Llama-3.1-8B-Instruct & Topic label\\
Yelp Polarity & GTE-large-en-v1.5 & Llama-3.1-8B-Instruct & Sentiment label\\
DBpedia & GTE-large-en-v1.5 & Llama-3.1-8B-Instruct & Entity label\\
\bottomrule
\end{tabular*}
\end{table}

\paragraph{Request order.}
On the four vCache workloads we keep duplicate prompts and paraphrase families together when splitting the data. We reserve 3,001 Classification, 3,008 Arena, 3,009 Search and 3,000 Combo requests for training and a further 500 per workload for validation. We replay the remaining requests in their original order. For AG News, Yelp Polarity and DBpedia, we combine the training and test splits, retaining duplicates. We preserve the supplied order on AG News and Yelp Polarity and use one fixed shuffle for DBpedia. The frozen Classification segmenter transfers directly to all three workloads. We use greedy decoding to obtain a single response label for each request.

\paragraph{Scoring.}
Each method maintains its own cache. Verification compares the proposed response to the observed outcome after a call. For evaluation, we apply the matching rules in Table~\ref{tab:replay_labels} to each reuse. We average the cumulative rates at each request index over three random seeds for the adaptive policies. One fixed-threshold GPTCache trajectory per workload supplies the comparison at every budget.

\paragraph{Live serving.}\phantomsection\label{app:live}
We serve the 41,499 Classification requests with Llama-3.3-70B-Instruct in BF16 using two-way tensor parallelism. The client encodes each incoming request and waits for the answer before issuing the next. Audited requests count as backend calls. Table~\ref{tab:live_serving} reports mean counts rounded to the nearest call and mean elapsed time in minutes.

\newcommand{\streamlink}[3]{%
  \noindent\hyperref[fig:#1-#2]{\ref*{fig:#1-#2}\quad #3\dotfill\pageref*{fig:#1-#2}}\par}
\newcommand{\streamindex}[3]{%
  \begin{minipage}[t]{.47\linewidth}
    \setlength{\parskip}{2.5pt}%
    \noindent\textbf{\hyperref[app:#1]{\ref*{app:#1}.\enspace #2}}\par\smallskip
    \streamlink{#3}{classification}{Classification}
    \streamlink{#3}{arena}{Arena}
    \streamlink{#3}{search}{Search}
    \streamlink{#3}{combo}{Combo}
    \streamlink{#3}{ag}{AG News}
    \streamlink{#3}{yelp}{Yelp Polarity}
    \streamlink{#3}{db}{DBpedia}
  \end{minipage}}
\par\medskip
\noindent\streamindex{offline}{Common Test Streams}{full}\hfill
\streamindex{original}{Original Streams}{orig}\par
\clearpage

\setcounter{secnumdepth}{3}
\makeatletter
\newcommand{\streamtitle}{\@startsection{subsubsection}{3}{\z@}{-0.08in}{0.065in}{\normalfont\Large\bfseries\raggedright}}
\makeatother
\newcommand{\streamsection}[2]{%
  \refstepcounter{subsection}\label{app:#1}%
  \addcontentsline{toc}{subsection}{\protect\numberline{\thesubsection}#2}}
\newcommand{\replaypage}[3]{%
  \streamtitle{#2}\label{fig:\streamgroup-#3}%
  \begingroup\centering\setlength{\parskip}{0pt}%
  \streamplot{#1}\par
  \endgroup
  \clearpage}
\streamsection{offline}{Common Test Streams}
\newcommand{\streamgroup}{full}
\newcommand{\streamplot}[1]{\includegraphics[page=#1,width=\linewidth,height=.951\textheight,keepaspectratio]{astral_results_dec16.pdf}}
\replaypage{3}{Classification}{classification}
\replaypage{4}{Arena}{arena}
\replaypage{5}{Search}{search}
\replaypage{6}{Combo}{combo}
\replaypage{7}{AG News}{ag}
\replaypage{8}{Yelp Polarity}{yelp}
\replaypage{9}{DBpedia}{db}

\streamsection{original}{Original Streams}
\renewcommand{\streamgroup}{orig}
\renewcommand{\streamplot}[1]{\includegraphics[page=#1,width=\linewidth,height=.951\textheight,keepaspectratio]{astral_original_dec16.pdf}}
\replaypage{1}{Classification}{classification}
\replaypage{2}{Arena}{arena}
\replaypage{3}{Search}{search}
\replaypage{4}{Combo}{combo}
\replaypage{5}{AG News}{ag}
\replaypage{6}{Yelp Polarity}{yelp}
\replaypage{7}{DBpedia}{db}

\section{Online Text Algorithm}
\label{app:text_algorithm}
\paragraph{Features and fitting.}
Let $i$ be the selected entry and $y=Y_i$. Among positive-weight candidates with another label, let $d$ denote the gap between $\phi_i$ and the largest competing score, and let $h$ indicate that such a competitor exists. Set $d=h=0$ if none exists. Put $n_{\mathrm{eff}}=M_y^2/\sum_{j:Y_j=y}s_j^2$. If $i$ has passed $k_i$ of its $n_i$ prior checks, its feature vector before the current decision is
\[
 z_t=\left(s_i,\ \phi_i/1.5,\ d/1.5,\ h,\ M_y/W,\ n_{\mathrm{eff}}/(n_{\mathrm{eff}}+10),\ (k_i+1)/(n_i+2),\ \log(1+n_i)\right).
\]
Within each task and output format, we standardize the eight features and fit an unweighted logistic regression ($C=1$) on the latest 5,000 verified proposals. The first fit needs at least 200 observations, including five of each outcome. We refit after 100 further verified proposals when both classes still have sufficient support. In offline replay, Search needed extra checks to reach five correct proposals, while the Arena subset of Combo had none and stayed in warm-up.

\paragraph{Threshold estimation.}
Every 100 processed requests we refresh a single threshold across tasks and formats. Let $\mathcal W_t$ contain the latest 5,000 requests (or all requests so far), and let $V_t(\theta)$ contain its verified requests whose predecision prediction was at least $\theta$. A rejected proposal is always verified, whereas an admitted proposal is verified with probability $\varepsilon$. Using the probability assigned at the original decision, we estimate erroneous reuse at threshold $\theta$ as
\begin{equation}
 \widehat e_t(\theta)=\frac{1-\varepsilon}{|\mathcal W_t|}\sum_{u\in V_t(\theta)}\frac{1-c_u}{\pi_u},
 \qquad \pi_u=1-I_u(1-\varepsilon).
 \label{eq:threshold_ipw}
\end{equation}
The denominator includes every processed request in the window, including those without a score. With at least 200 scored requests, we choose the smallest $\theta\in\{0,.01,\ldots,1\}$ satisfying $\widehat e_t(\theta)\le\delta$. Otherwise, or if no threshold qualifies, we call the backend. This estimate sets the proposal threshold. The separate gate in Eq.~\eqref{eq:astral_budget_gate} enforces the prefix guarantee. The text experiments use $\varepsilon=0.1$ and $\alpha_{\rm ctl}=0.05$.

\begin{algorithm}[H]
\caption{\textsc{AstralCache} on a text stream}\label{alg:astralcache}
\begin{algorithmic}[1]
\REQUIRE Cache $D$, pool limit $K_{\max}$, parameters $\delta,\varepsilon,\alpha_{\rm ctl}$
\STATE Initialize an empty learning history, an always-call threshold and $B_0=J_0=0$.
\FOR{each request $x_t$}
  \STATE \textcolor{acRetrieval}{\textbf{Retrieval.}} Retrieve up to $K_{\max}$ comparable entries. Compute weights and $W$.
  \STATE \textcolor{acCompetition}{\textbf{Competition.}} If $W>0$, accumulate label masses, maximize Eq.~\eqref{eq:exact_competition_score}, and form $z_t$.
  \STATE \textcolor{acAdmission}{\textbf{Admission.}} Score the proposal if its predictor is ready. Apply the threshold and Eq.~\eqref{eq:astral_budget_gate}, taking $I_t=0$ for an unscored request.
  \STATE Set $\pi_t=1-I_t(1-\varepsilon)$. Draw a fresh audit coin on admission, else set $A_t=0$. Set $R_t=I_t(1-A_t)$.
  \IF{$R_t=1$}
     \STATE Set the output to the selected cached response.
  \ELSE
     \STATE Call the backend, store its response, and set it as the output.
     \IF{a proposal exists}
        \STATE Compare the proposal with the backend. Record $(z_t,c_t,\pi_t)$ and update the entry's check history.
        \STATE Fit or refresh the shared predictor when the verified-sample criteria above hold.
     \ENDIF
  \ENDIF
  \STATE Increment $J_t$ only on an incorrect random audit. Update $B_t$ by Eq.~\eqref{eq:astral_certificate}.
  \STATE Append this request to the threshold window with its predecision score if available, $\pi_t$ and any observed outcome. Refresh by Eq.~\eqref{eq:threshold_ipw} every 100 requests.
  \STATE Output the response.
\ENDFOR
\end{algorithmic}
\end{algorithm}

\clearpage
\section{Extended Related Work}\label{app:related-work}
\subsection{Semantic Response Caching}
GPTCache makes the embedding model, vector search, and match evaluation configurable in a semantic cache \citep{bang2023gptcache}. SCALM studies response caching for automated chat services \citep{li2024scalm}, and \citet{zhu2024efficient} examine embedding similarity as a basis for prompt caching. Context changes what counts as a match. MeanCache records query context chains, while SmartCache indexes conversational turns and uses both the query and its context to retrieve responses \citep{gill2025meancache,yu2025smartcache}. GenCache addresses a different source of variation: related prompts may share a response structure but require different details. It uses the cached structure to generate a response adapted to the new prompt \citep{chakraborty2025gencache}.

vCache learns when to reuse an entry by checking its answer against the backend across requests \citep{schroeder2026vcache}. MVR-cache learns where to segment a prompt and uses the resulting segment matches to select the entry passed to this policy \citep{noshad2026mvrcache}. The two systems thus differ in retrieval but share an admission policy.

In concurrent work, \citet{cui2026surplus} show that entry-specific policies can leave much of the error budget unused. Their system, Surplus, pools feedback across paraphrases to estimate the risk of reusing the nearest match and uses random audits to adjust its reuse threshold. Both Surplus and \textsc{AstralCache} share feedback across entries to decide \emph{whether to reuse} an answer. \textsc{AstralCache} also uses evidence across entries to decide \emph{which answer to propose}. Its Shapley scores account for support and conflict among candidates, so a lower-ranked match can overtake the nearest one.

\subsection{Retrieval Representations and Reuse in Serving}
ColBERT retains token-level vectors so query terms can each match a relevant part of a document \citep{khattab2020colbert}. ColBERTv2 reduces storage through residual compression and improves supervision for late interaction \citep{santhanam-etal-2022-colbertv2}. MVR-cache uses learned prompt segments and averages the best matches in both directions \citep{noshad2026mvrcache}. In our framework the retriever supplies one weight for each cached response. This interface lets the same candidate utility operate on whole-prompt or segment-level evidence. Serving systems can also exploit repeated text before an answer exists. Prompt Cache reuses attention states for recurring prompt modules, reducing the work required to prefill a request that still needs generation \citep{gim2024promptcache}.

\subsection{Shapley Valuation and Neighbor-Based Prediction}
The Shapley value averages a player's marginal contribution over possible arrival orders \citep{shapley1953value}. Data Shapley uses training examples as players and model performance as utility \citep{ghorbani2019data}. \citet{pmlr-v89-jia19a} develop efficient approximations for this setting. Distributional Shapley values an example relative to a population of possible training sets \citep{pmlr-v119-ghorbani20a}. Beta Shapley changes the weight assigned to coalition sizes, and Data Banzhaf studies the stability of rankings under noisy utility evaluations \citep{pmlr-v151-kwon22a,pmlr-v206-wang23e}.

For nearest-neighbor prediction, the structure of the utility can make valuation exact. \citet{jia2019knn} exploit the ordering of neighbors; TKNN-Shapley uses a threshold neighborhood and local counts \citep{wang2023tknn}. Here the players are cached responses retrieved for one request. A pair contributes through its match weights and agreement on the answer. Splitting each pair's contribution equally gives all candidate scores in two passes over the pool. The statistical question is whether the selected label approaches Bayes risk as the cache grows. Classical results on nearest-neighbor classification and local regression motivate our conditions on neighborhood radius and weighted label frequencies \citep{cover1967nearest,stone1977consistent}.

\subsection{Selective Prediction and Sequential Error Control}
Selective prediction trades coverage for accuracy by allowing a model to abstain. SelectiveNet learns a predictor and a selection function jointly, measuring risk on the examples it accepts \citep{pmlr-v97-geifman19a}. A semantic cache can obtain fresh feedback when it declines to answer or audits a proposed hit. Its user-facing budget counts erroneous reuses among all requests processed so far. Time-uniform concentration and confidence sequences give tools for controlling a process across successive observation times \citep{howard2020timeuniform,howard2021sequences}. Our certificate uses the observed errors on randomly audited admissions to bound the errors accumulated on actual reuses.

\end{document}